\documentclass[runningheads]{llncs}
\usepackage[T1]{fontenc}
\usepackage{graphicx}
\usepackage{times}
\usepackage{soul}
\usepackage{url}
\usepackage[hidelinks]{hyperref}
\usepackage[utf8]{inputenc}
\usepackage[small]{caption}
\usepackage{amsmath}
\usepackage{booktabs}
\usepackage{algorithm}
\usepackage{algorithmic}
\usepackage[switch]{lineno}
\usepackage{amssymb}
\usepackage{enumitem}
\usepackage{multirow}
\usepackage{makecell}
\usepackage{pifont}
\usepackage{subfig}
\usepackage{float}
\begin{document}
\title{From Solving Ability to Solvability: A Two-Stage Verifiable Reward-based Policy Optimization Framework for Math Word Problem Generation}
\titlerunning{Solvable Math Word Problem Generation}
\author{Zhuoxuan Jiang\inst{1}\thanks{Corresponding author.}\orcidID{0009-0009-9517-1091} \and
Jing Chen\inst{2}\orcidID{0009-0005-2776-2237} \and
Tianyang Zhang\inst{3}\orcidID{0000-0001-5088-2222} \and
Wen Si\inst{1}\orcidID{0000-0002-9569-6092} \and
Shaohua Zhang\inst{1}}
\authorrunning{Z. Jiang et al.}
\institute{Shanghai Business School, Shanghai, China \\
\email{\{jzx,siw,zhangsh\}@sbs.edu.cn} \and
Shanghai Jiaotong University, Shanghai, China \\
\email{mangguo185@sjtu.edu.cn} \and
QuiverAI, San Francisco, CA, USA \\
\email{tzhang@aggies.ncat.edu}}
\maketitle              % typeset the header of the contribution
\begin{abstract}
Automatically generating reliable math word problems (MWPs) is both important and challenging. Although recent approaches based on large language models (LLMs) have shown promising progress, they still struggle to guarantee the solvability of generated problems. In this paper, we investigate how the intrinsic problem-solving capabilities of LLMs affect solvability in MWP generation and propose a novel Two-stage Verifiable Reward-based Policy Optimization framework (TVRPO) for training a more reliable problem generation model. In Stage 1, we introduce Solver-Enhanced Policy Optimization (SEPO) to train a Problem Solver Model, termed ProSolver, with substantially enhanced problem-solving ability. In Stage 2, ProSolver is repurposed as a calibration reward model to guide the training of a Problem Generator Model, termed ProGenerator, through our proposed Generation-Calibrated Policy Optimization (GCPO) method. For both stages, we design new verifiable reward functions and use carefully curated small-scale datasets to guide the training process. Extensive experiments using various LLM backbones demonstrate that TVRPO consistently improves the generation of solvable MWPs compared with strong baselines. Our work highlights the promising potential of explicitly incorporating problem-solving ability into the generation of mathematically rigorous content.

\keywords{Math word problem generation  \and Reinforcement learning with verifiable rewards \and Solvability.}
\end{abstract}
\section{Introduction}
Math word problems (MWPs) are important teaching and learning resources in mathematics education, as solving them highlights students’ abilities in language comprehension, mathematical modeling, and equation derivation~\cite{verschaffel2020word}. MWPs are widely used in various teaching scenarios, including quizzes, homework, and examinations. Furthermore, adaptive learning theories also rely on student-specific problems to support the learning process~\cite{ku2002student}. Therefore, efficiently generating MWPs is a crucial and meaningful task for educational activities.

Traditionally, the production of reliable MWPs has relied heavily on the expertise of mathematics teachers and domain experts. While this ensures problem quality, the process is both time-consuming and inefficient. Consequently, it is essential to explore methods for the task of automatic MWP generation.

\begin{figure}[t]
    \centering
    \includegraphics[width=1\linewidth]{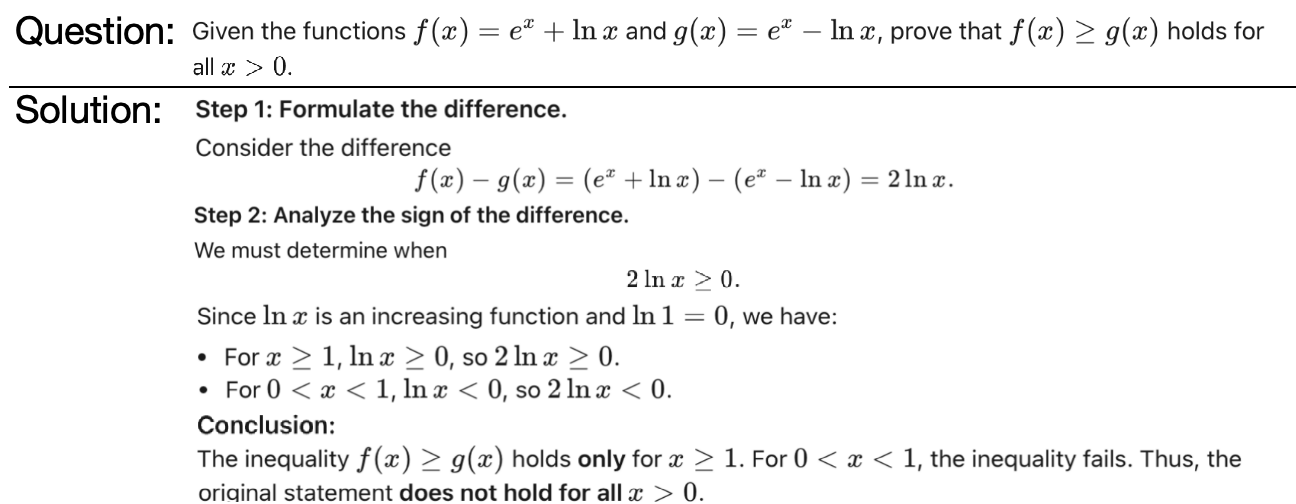}
    \caption{An example of an unsolvable MWP generated by an LLM, whose generated solution is inevitably incorrect because the problem itself is invalid.}
    % \vspace{-1ex}
    \label{fig:solvable}
\end{figure}

With the rapid development of large language models (LLMs), their strong content generation capabilities~\cite{qin2024diffusiongpt,wilson2025cap} have made them promising tools for MWP generation. However, although LLMs have shown potential in mathematical reasoning~\cite{cobbe2021training} and code generation~\cite{chen2021evaluating,brown2020language,touvron2023llama,openai2023gpt4}, their application in problem generation remains constrained by the solvability and educational adaptability of the generated problems~\cite{patel2025get}. 
% existing LLMs and current approaches still face challenges in ensuring the solvability of generated problems~\cite{patel2025get}. 
As illustrated in Figure~\ref{fig:solvable}, generated problems may appear well-formed but still contain hidden flaws, e.g., unsolvable conditions, mismatched solutions, or erroneous answers. Since such flaws are difficult to detect from surface descriptions, large-scale human calibration is often required, reducing efficiency and limiting educational applicability. Therefore, ensuring solvability is a core challenge in automatic MWP generation.
% As illustrated in Fig.~\ref{fig:solvable}, even the widely-used GPT-4 frequently produces unsolvable problems.

By our observation, we find the solvability cannot be judged by superficial features alone, but requires deep mathematical reasoning for verification. Existing studies often separate problem generation from problem solving, resulting in MWPs that lack rigorous mathematical verification~\cite{polozov2015personalized,kushman2014learning}. Although LLM-based approaches like MATHWELL~\cite{christ2024mathwell} attempt to incorporate teacher annotations, they have not fully bridge the gap between problem solving and generating, and still leave the issues of solvability and logical consistency.

On the other hand, recent breakthroughs in reinforcement learning (RL) in mathematical reasoning and programming offer new possibilities to address these issues. Research has shown that RL techniques (e.g., rule-based rewards and policy optimization) can significantly enhance a model's reasoning capabilities~\cite{guo2025deepseek}. For example, DeepSeek-Math~\cite{shao2024deepseekmath} and InternLM-Math~\cite{ying2024internlm} achieved more efficient mathematical problem solving by combining RL with contextual learning. These advances inspire us to explore whether the advantages of RL can be integrated with problem generation tasks, employing verifiable reward mechanisms to ensure the solvability and logical rigor of generated problems. However, existing studies have not adequately investigated how problem-solving capabilities can directly guide the generation process, nor have they designed a unified framework to tightly couple solving and generation, which is the key issue our study aims to address.

To this end, this paper focuses on the task of MWP generation and explores how to produce reliable, specifically solvable, problems with LLMs. From our preliminary study, we argue that the inherent problem-solving capability of LLMs influences the solvability of newly generated MWPs (This is verified by the experiments in Section 4). Building on this assumption, we propose a novel Two-stage Verifiable Reward-based Policy Optimization framework (TVRPO), designed to train a reliable problem generation model by explicitly leveraging the problem-solving ability of LLMs.

More specifically, in Stage 1, we propose a Solver-Enhanced Policy Optimization (SEPO) method to train a significantly improved Problem Solver Model (ProSolver) with a specially designed reward function. In Stage 2, the trained ProSolver is used as the calibration reward model to guide the training on a Problem Generator Model (ProGenerator), through our proposed Generation-Calibrated Policy Optimization (GCPO) method, enabling it to generate solvable problems. The TVRPO framework can explicitly establish the connection between problem-solving ability and solvable problem generation, thereby producing more reliable MWPs. Extensive experiments on various LLMs and datasets all demonstrate that the TVRPO framework can help achieve significantly incremental performance in generating solvable MWPs. This work reveals the promising benefits of explicitly incorporating problem-solving ability into the generation of mathematically rigorous content, especially when both the ProSolver and ProGenerator are relatively small and require only limited computational resources.

The contributions of this paper include:

\begin{itemize}
    \item We introduce a novel perspective for incorporating problem-solving capability optimization into math word problem (MWP) generation tasks and propose a Two-stage Verifiable Reward-based Policy Optimization framework (TVRPO) to realize and validate this approach.
    \item The proposed TVRPO framework enables collaborative optimization of problem-solving and problem-generation capabilities. In Stage 1, we introduce Solver-Enhanced Policy Optimization (SEPO) to train the Problem Solver Model (ProSolver). In Stage 2, we employ Generation-Calibrated Policy Optimization (GCPO) to train the Problem Generator Model (ProGenerator). Each stage is guided by a tailored reward function specifically designed to optimize the corresponding model.
    \item Extensive experiments are conducted using diverse open-source LLMs as backbones to evaluate the effectiveness of TVRPO. The framework not only achieves consistent performance gains over baselines in generating solvable MWPs but also provides a promising foundation and technical reference for future unified modeling of problem-solving and generation capabilities in mathematics\footnote{The complete datasets, instruction templates, and code will be made available in a forthcoming public repository.}.
\end{itemize}

\section{Related Work}

% Research on mathematical problem generation has progressed from template- and rule-based approaches to deep learning and LLM-driven methods. Early template- or rule-based work~\cite{deane2003automatic} ensured structural correctness but lacked flexibility. Recent LLM-based methods greatly expand generation capabilities~\cite{jiao2023automatic,qin2024math,zhou2023learning}, yet most approaches treat generation and solving separately: template-based methods largely decouple them, while neural methods rely on weak unidirectional constraints such as equation consistency~\cite{wang2021math}. This separation hampers solvability guarantees and prevents dynamic evaluation of problem-solving ability~\cite{christ2024mathwell,ying2024internlm,qin2023mathematical}.

\subsection{Mathematical Problem Generation}

Research on mathematical problem generation has evolved from template-based and rule-based approaches~\cite{nandhini2011math,williams2011generating} to deep learning and LLM-driven methods~\cite{liu2021mathematical,zhou2019towards,liu2024comet}. Early work relied on fixed templates or handcrafted rules~\cite{deane2003automatic,verschaffel2020word,walkington2013using}, which ensured structural correctness but lacked flexibility and diversity. Recent LLM-based methods greatly expanded the scope of problem generation~\cite{jiao2023automatic,qin2024math,zhou2023learning,niyarepola2022math,norberg2023rewriting}. However, most existing approaches treat ``generation'' and ``solving'' as separate tasks: template-based methods almost fully decouple them~\cite{polozov2015personalized}, while neural methods only establish weak associations via unidirectional constraints such as equation consistency~\cite{wang2021math}. This decoupled paradigm makes it difficult to explicitly guarantee solvability and prevents dynamic evaluation of the model’s problem-solving ability during generation~\cite{christ2024mathwell,ying2024internlm}, resulting in the inability to achieve the critical goal of ``solvability''~\cite{qin2023mathematical}.

\subsection{Mathematical Reasoning by RL}

Recent years have witnessed significant progress in applying RL methods into mathematical reasoning, with their core advantage lying in guiding models to progressively optimize reasoning capabilities through reward mechanisms. In problem solving, representative approaches include Supervised Fine-Tuning (SFT)-based traditional paradigms~\cite{shao2024deepseekmath}, RL-based optimization frameworks~\cite{huang2025vision,tan2025reason} and Emerging program synthesis techniques~\cite{drori2022neural}. DeepSeek-R1 pioneered the RL with Verifiable Rewards (RLVR) framework, which employs formatted outcome rewards and Group Relative Policy Optimization (GRPO) to stimulate complex reasoning abilities in models~\cite{guo2025deepseek}. This approach demonstrates performance surpassing supervised learning in mathematical problem-solving tasks. 

Studies show that policy optimization-based RL frameworks effectively enhance model performance in complex tasks, such as Algebraic solving~\cite{zhang2024llama}, Geometric proof~\cite{zhou2025aha}, and Symbolic computation~\cite{xie2025logic}.
The design of formatted reward functions proves particularly critical for generating verifiable reasoning chains~\cite{pan2025medvlm,peng2025lmm}. Notably, recent work successfully simulates ``Aha! moments'' in human problem-solving through hierarchical reward mechanisms~\cite{zhao2025r1}, while curriculum learning strategies significantly improve models' ability to handle multi-step reasoning~\cite{yang2025r1}.

These advances collectively demonstrate that RL not only optimizes final answer accuracy but also enhances the transparency and interpretability of reasoning processes~\cite{leng2025mmr1}. However, existing work primarily focuses on problem-solving tasks. How to leverage RL to enhance math problem generation quality is still less-studied, particularly by establishing feedback mechanisms between solving capability and problem quality.

\begin{figure*}[t]
\centering
\includegraphics[width=1\linewidth]{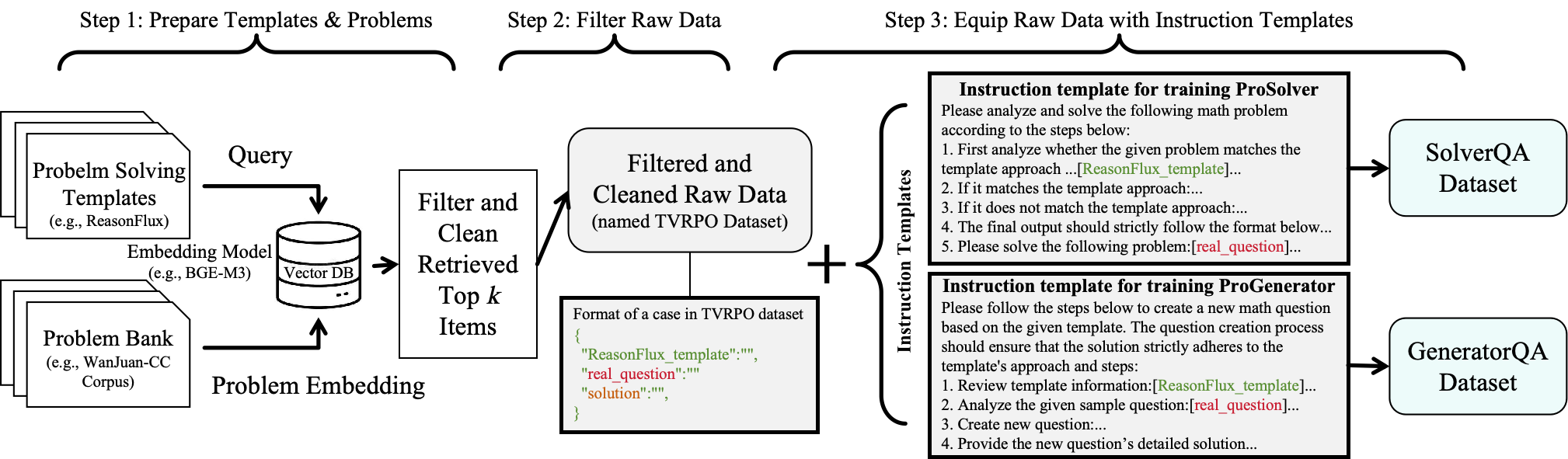}
% \vspace{-1ex}
\caption{Construction process of the two datasets used for training ProSolver and ProGenerator respectively.}
% \vspace{-3ex}
\label{fig:data_pipeline}
\end{figure*}

\begin{figure}[t]
\centering
\includegraphics[width=1\linewidth]{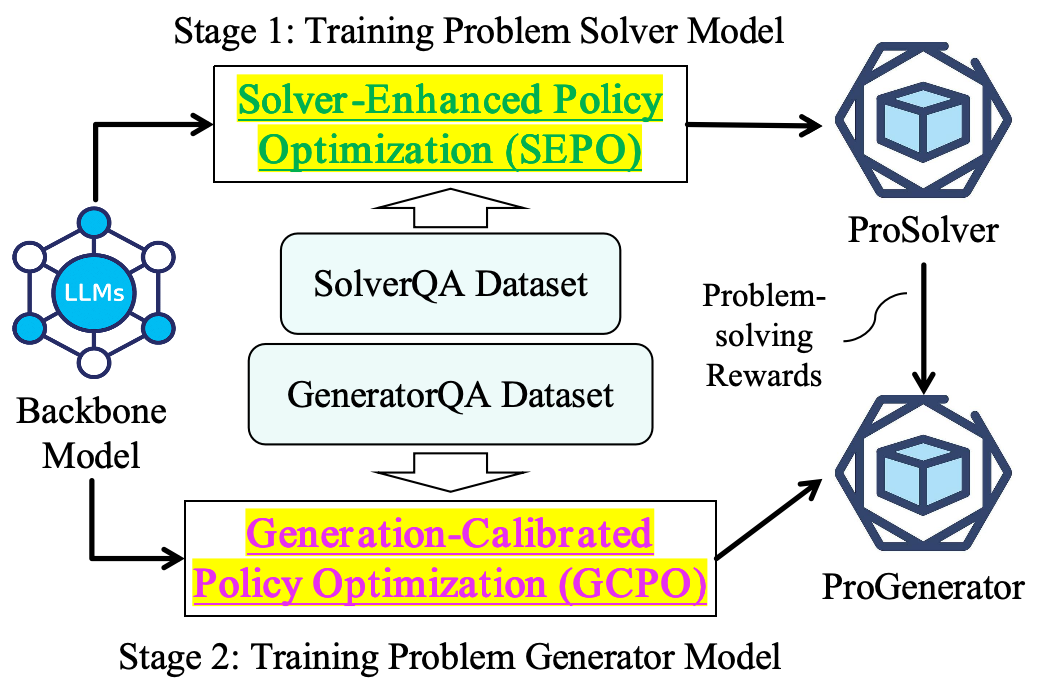}
% \vspace{-1ex}
\caption{Overview of the proposed Two-stage Verifiable Reward-based Policy Optimization framework (TVRPO).}
% \vspace{-3ex}
\label{fig:pipeline}
\end{figure}
\section{Method}
\label{sec:method}

To investigate whether problem-solving ability can influence problems' solvability, we propose the Two-stage Verifiable Reward-based Policy Optimization framework (TVRPO) to enhance the reliability of generated MWPs. Inspired by the RLVR~\cite{yeo2025demystifying} and GRPO~\cite{guo2025deepseek} methods, we introduce Solver-Enhanced Policy Optimization (SEPO) to train a Problem Solver Model (ProSolver) and Generation-Calibrated Policy Optimization (GCPO) to train a Problem Generator Model (ProGenerator). This two-stage framework is illustrated in Figure~\ref{fig:pipeline}. In the following, we describe the datasets and the methods for training.

\subsection{Datasets Construction}

Since TVRPO involves training two models, careful preparation of the training datasets is essential. To this end, we construct the datasets through a 3-step pipeline. This pipeline is designed to integrate the structured reasoning patterns provided by the templates with the diversity inherent in large-scale problem corpora, thereby ensuring that the resulting datasets are directly applicable for training.

% Since there are two models in TVRPO to be trained, it is important to prepare the training datasets, which are constructed in a pipeline of three steps. The pipeline is designed to integrate the structured reasoning patterns of templates with the diversity of large-scale problem corpora, ensuring that the datasets are directly usable for model training.

In the first step of preparing problem-solving templates and corresponding problems, as illustrated in Figure~\ref{fig:data_pipeline}, we adopt the ReasonFlux template library~\cite{yang2025reasonflux}, which provides structured information including representative example problems, hierarchical reasoning flows, application scenario descriptions, and template summaries.
To construct the problem set, we collect multiple-choice question–solution pairs from the large-scale MWP corpus WanJuan-CC\footnote{github.com/opendatalab/WanJuan2.0-WanJuan-CC}. Each question–solution pair is aligned with a structured reasoning template from ReasonFlux using an embedding-based retrieval approach. Specifically, the WanJuan-CC data are encoded into vector representations using the BGE-M3 embedding model~\cite{chen2024bge} and stored in a vector database. The ReasonFlux templates are then used as queries to retrieve the top-$k$ most relevant items (e.g., $k = 20$) from the database.
The motivation for aligning ReasonFlux templates with WanJuan-CC samples is to leverage the templates as structured chain-of-thought guidance, thereby facilitating the construction of high-quality instruction data for subsequent training stages.

In the second step of filtering and cleaning retrieved raw data, multiple quality control measures are applied: (1) \textit{Answer format validation} ensures that mathematical expressions and final answers conform to standardized \LaTeX{} formatting; (2) \textit{Multiple-solution detection and logical consistency checking} are conducted to filter out ambiguous samples or those with incomplete reasoning chains; (3) \textit{Semantic integrity assessment} guarantees that the problem statements and reasoning processes remain coherent and comprehensible. After obtaining the filtered and cleaned results, the data is transformed into JSON format with three keys where the detail is shown in Figure~\ref{fig:data_pipeline}.
% ``ReasonFlux\_template'' for the ReasonFlux templates, ``real\_question'' for the question descriptions, and ``solution'' for the corresponding answers.

In the last step, we design two instruction templates for training the ProSolver and ProGenerator, respectively (as shown in Figure~\ref{fig:data_pipeline}), and the raw data is integrate with different instruction templates to construct the SolverQA dataset and GeneratorQA dataset for training each model.

The SolverQA Dataset integrates template descriptions, application scenarios, and corresponding problems into complete problem–solution pairs, ensuring the preservation of the full logical reasoning chain for training step-by-step problem-solving capabilities. The GeneratorQA Dataset is derived from the similar instruction template framework but with reference answers removed while retaining the logical scaffolding of each problem. 

\subsection{Training ProSolver by SEPO}

To train the ProSolver model with the SolverQA dataset, various open-sourced LLMs can be adopted as the backbones. We define a policy $\pi_{\theta}(y\,|\,x)$ that outputs a step-by-step solution $y$ for a given question $x$. We employ GRPO~\cite{guo2025deepseek} with PPO-style clipping. For each $x$, we draw $G$ roll-outs $\{y_i\}_{i=1}^{G}$ from the behavior policy $\pi_{\text{old}}(\cdot\,|\,x)$ and compute the group-centered advantage ($A_i$) and probability ratio ($r_i$):
\begin{equation}\label{eq:adv}
\resizebox{0.88\hsize}{!}{$
\displaystyle
A_i \,=\, R(x, y_i)\;-\; \frac{1}{G}\sum_{j=1}^{G} R(x, y_j),
\qquad
r_i \,=\, \frac{\pi_{\theta}(y_i\,|\,x)}{\pi_{\text{old}}(y_i\,|\,x)}.
$}
\end{equation}

The SEPO objective applies PPO clipping with a KL penalty toward the frozen base policy $\pi_{\theta_0}$:
\begin{equation}
\resizebox{0.88\hsize}{!}{$
\begin{aligned}
\mathcal{J}_{\text{SEPO}}(\theta)&=\mathbb{E}_{x\sim\mathcal{V}_1} \Big[ \frac{1}{G}\sum_{i=1}^{G}\min\left( r_iA_i, \operatorname{clip}(r_i, 1-\epsilon, 1+\epsilon) A_i \right)\\&-\beta D_{\mathrm{KL}}(\pi_{\theta}(\cdot|x)\|\pi_{\theta_0}(\cdot|x))\Big].
\end{aligned}
\label{eq:sepo}
$}
\end{equation}

The overall solver reward consists of three components—answer accuracy, format correctness, and adherence to ReasonFlux templates—computed by averaging three binary sub-rewards:
\begin{equation}
\resizebox{0.88\hsize}{!}{$
R_{\text{solver}}(x,y)\;=\;\tfrac{1}{3}\!\left(R_{\text{acc}}(x,y)+R_{\text{format}}(y)+R_{\text{template}}(x,y)\right),
$}
\end{equation}
where $R_{\text{acc}}(x,y)=1$ if the final answer extracted from $y$ matches the ground-truth answer of $x$, otherwise $0$; $R_{\text{format}}(y)=1$ if $y$ conforms to the required tags and contains exactly one placeholder \verb|\boxed{...}| in the final answer, otherwise $0$; and $R_{\text{template}}(x,y)=1$ if the reasoning in $y$ adheres to the ReasonFlux template ID associated with $x$, otherwise $0$. 
This composite reward design encourages solutions that are correct, well-formatted, and consistent with the specified template.

\subsection{Training ProGenerator by GCPO}

To train the ProGenerator model, the same LLM is used again as the backbone model.
A policy $\pi_{\phi}(p\,|\,z)$ that generates MWPs $p$ conditioned on prompt/context instructions $z$ from the GeneratorQA dataset can be defined. For each $z$, we draw a group $\{p_i\}_{i=1}^{G}$ from the behavior policy $\pi_{\phi_{\text{old}}}(\cdot\,|\,z)$ and compute $A_i$ and $r_i$ as in Eq.~\eqref{eq:adv}. The generator model is optimized using the clipped–KL GRPO objective in Eq.~\eqref{eq:sepo}, with the current policy $\pi_{\phi}$ and the frozen base generator $\pi_{\phi_0}$ serving as the KL prior. The total reward function is also three-fold, computed by averaging three binary sub-rewards:
\begin{equation}
\resizebox{0.88\hsize}{!}{$
R_{\text{gen}}(p)\;=\;\tfrac{1}{3}\!\left(R_{\text{acc}}^{\text{gen}}(p)+R_{\text{format}}^{\text{gen}}(p)+R_{\text{solv}}(p)\right),
$}
\end{equation}
where $R_{\text{solv}}(p)=1$ if ProSolver returns a valid \verb|\boxed{...}| final answer for $p$ under the same format constraints, otherwise $0$; $R_{\text{acc}}^{\text{gen}}(p)=1$ if the generated final answer matches the ProSolver’s final answer, otherwise $0$; and $R_{\text{format}}^{\text{gen}}(p)=1$ if $p$ (and any provided solution) satisfies required tags, balanced math markup, and contains exactly one \verb|\boxed{...}| final answer, otherwise $0$. This aligns generation with solvability, answer consistency, and format compliance.

\section{Experiment}

\begin{table}[t]
\centering
\caption{Performance comparison on the metric of solution accuracy (SA, \%) of ProSolver.}
% \vspace{-3ex}
\label{problem-solving-results}
% \small
\resizebox{\linewidth}{!}{
\begin{tabular}{|lc|c|c|c|}
\hline
Backbone Model & SEPO & \textit{SolverQA} & \textit{CMM-Math} & \textit{Gaokao-MathQA} \\
\hline
\multirow{2}{*}{\makecell[c]{Qwen2.5-7B-Instruct}} & \ding{55} & 43.00 & 63.16 & 43.31 \\
& \ding{51} & \textbf{68.69} & \textbf{70.68} & \textbf{63.95} \\
\hline
\multirow{2}{*}{\makecell[c]{Qwen3-8B}} & \ding{55} & 71.00 & 56.02 & 40.99 \\
& \ding{51} & \textbf{83.00} & \textbf{70.68} & \textbf{62.50} \\
\hline
\multirow{2}{*}{\makecell[c]{DeepSeek-Math-7B-RL}} & \ding{55} & 35.00 & 52.26 & 40.99 \\
& \ding{51} & \textbf{54.00} & \textbf{53.01} & \textbf{45.93} \\
\hline
\multirow{2}{*}{\makecell[c]{DeepSeek-R1-Distill-Qwen-7B}} & \ding{55} & 16.00 & 47.74 & 18.90 \\
 & \ding{51} & \textbf{42.00} & \textbf{75.56} & \textbf{55.52} \\
\hline
\multirow{2}{*}{\makecell[c]{LLaMA-3-8B-Instruct}} & \ding{55} & 17.00 & 26.69 & 13.08 \\
& \ding{51} & \textbf{45.00} & \textbf{37.22} & \textbf{28.78} \\
% \multirow{2}{*}{\makecell[c]{Qwen2.5-14B-Instruct}} & \ding{55} & 52.00 & 68.80 & 67.15 \\
% & \ding{51} & \textbf{43.00} & \textbf{40.39} & \textbf{37.50} \\
% \hline
% \multirow{2}{*}{\makecell[c]{Qwen3-14B}} & \ding{55} & 97.00 & 92.86 & 90.99 \\
% & \ding{51} & \textbf{65.00} & \textbf{57.87} & \textbf{54.14} \\
\hline
\hline
\multicolumn{5}{|c|}{The models listed below are not compatible with the SEPO training and are provided for reference only.}\\
\hline
InternLM2.5-7B-Chat & \ding{55} & 37.00 & 39.85 & 36.63 \\
GLM-4-9B-Chat & \ding{55} & 32.00 & 43.98 & 28.49 \\
GLM-4.5 (Closed-source) & \ding{55} & 89.00 & 89.85 & 82.85 \\
DeepSeek-R1 (Closed-source) & \ding{55} & 14.00 & 50.38 & 16.57 \\
GPT-4o (Closed-source) & \ding{55} & 39.00 & 60.90 & 59.59 \\
GPT-5 (Closed-source) & \ding{55} & 94.00 & 90.23 & 94.69 \\
\hline
\end{tabular}
}
% \vspace{-2ex}
\end{table}

\begin{table*}[t]
\centering
% \scriptsize
% \setlength{\tabcolsep}{6pt}
\caption{Performance comparison on MWP generation with various open-source LLMs as backbones. Values in parentheses indicate the variances in ten times for each experiment. ``--'' denotes variance $<0.1$. \dag~ denotes the second-best value, and \ddag~ denotes the third-best value.}
% \vspace{-4ex}
\label{tab:read_solve}
\resizebox{\linewidth}{!}{
\begin{tabular}{|lcc|cc|cc|c|}
\hline
\multirow{2}{*}{\makecell[c]{Backbone Model}} & \multirow{2}{*}{\makecell[c]{SEPO}} & \multirow{2}{*}{\makecell[c]{GCPO}} & \multicolumn{2}{c|}{Readability} & \multicolumn{2}{c|}{Solvability} & \multicolumn{1}{c|}{Diversity} \\
\cline{4-8}
& & & LF (1-5) $\uparrow$ 
& LC (1-5) $\uparrow$ 
& BS (0-1) $\uparrow$ 
& CS (1-5) $\uparrow$ 
& DV (1-5) $\uparrow$ \\
% InternLM2.5-7B-Chat     & \ding{55} & 3.82 (0.97) & 2.20 (1.52) & 0.56 (0.25) & 2.03 (1.71) & 2.35 (0.63) \\
% GLM-4-9B-Chat          & \ding{55} & 3.95 (0.24) & 1.96 (1.25) & 0.64 (0.23) & 2.33 (1.47) & 2.41 (0.38) \\
% Qwen3-8B               & \ding{55} & 2.80 (2.73) & 2.35 (2.65) & 0.45 (0.25) & 2.44 (2.80) & 1.94 (0.97) \\
% Qwen2.5-14B-Instruct   & \ding{55} & 4.35 (0.23) & 2.89 (2.10) & 0.67 (0.22) & 3.32 (1.86) & 2.57 (0.38) \\
% Qwen3-14B              & \ding{55} & 4.42 (0.27) & 4.51 (0.80) & 0.92 (--)   & 4.73 (0.58) & 2.79( 0.42) \\
% \hline
% \multirow{2}{*}{\makecell[c]{Qwen2.5-14B-Instruct}}   & \ding{55} & 4.35 (0.23) & 2.89 (2.10) & 0.67 (0.22) & 3.32 (1.86) & 2.57 (0.38) \\
% & \ding{51} & \textbf{2.79 (0.25)} & \textbf{2.58 (2.26)} & \textbf{0.49 (0.25)} & \textbf{2.74 (1.47)} & \textbf{1.55 (0.40)} \\
% \hline
% \multirow{2}{*}{\makecell[c]{Qwen3-14B}}      & \ding{55} & 4.42 (0.27) & 4.51 (0.80) & 0.92 (--)   & 4.73 (0.58) & 2.79 (0.42) \\
% & \ding{51} & \textbf{2.66 (0.93)} & \textbf{2.31 (2.72)} & \textbf{0.39 (0.24)} & \textbf{2.42 (1.02)} & \textbf{1.69 (0.70)} \\
\hline
\multirow{5}{*}{\makecell[c]{Qwen2.5-7B-Instruct}}    & \ding{55} & \ding{55} & \textbf{3.99} (0.73) & 2.32 (1.73) & 0.55 (0.25) & 2.70 (1.63) & \textbf{2.53 (0.55)} \\
& \ding{55} & \ding{51} & 4.44(0.49) & \textbf{4.16(1.57)} & \textbf{0.92(0.07)} & \textbf{4.24(1.96)} & 1.96(0.14) \\
& \ding{51} & \ding{55} & 3.43(1.07) & 2.94(2.68) & 0.56(0.25) & 2.19(1.92) & 2.00(0.57) \\
& \ding{51} & \ding{51} & 3.93 (0.41) & 2.30 (1.50) & 0.66 (0.23)\ddag & 2.96 (1.69)\dag & 2.35 (0.49) \\
& \ding{55} (w/ GPT-5) & \ding{51} & 3.72(0.48) &1.88(0.96) & 0.67(0.20)\dag & 2.93(1.14)\ddag & 1.79(0.37) \\
\hline
\multirow{5}{*}{\makecell[c]{Qwen3-8B}}         & \ding{55} & \ding{55} & 2.80 (2.73) & 2.35 (2.65) & 0.45 (0.25) & 2.44 (2.80) & 1.94 (0.97) \\
& \ding{55} & \ding{51} & 3.30(2.68) & 2.97(3.14) & 0.57(0.25)\ddag & 3.18(3.20)\dag & 1.83(0.55) \\
& \ding{51} & \ding{55} & 3.57(1.64) & 2.03(1.71) & 0.54(0.25) & 2.08(1.63) & 2.11(0.73) \\
& \ding{51} & \ding{51} & \textbf{3.87 (0.74)} & 2.40 (2.09) & 0.60 (0.24)\dag & 2.85 (2.02)\ddag & \textbf{2.18 (0.52)} \\
& \ding{55} (w/ GPT-5) & \ding{51} & 3.71(1.92) & \textbf{3.16(2.48)} & \textbf{0.63(0.21)} & \textbf{3.37(2.71)} & 1.74(0.43) \\
\hline
\multirow{5}{*}{\makecell[c]{DeepSeek-Math-7B-RL}}
& \ding{55} & \ding{55} &1.50 (1.38) & 1.28 (0.69) & 0.16 (0.14) & 1.23 (0.63) & 1.25 (0.43) \\
& \ding{55} & \ding{51} & 4.81(0.18) & 4.36(1.81) & 0.97(0.03)\dag & 4.54(1.16)\ddag & \textbf{1.77(0.38)} \\
& \ding{51} & \ding{55} & 2.35(2.37) & 1.62(1.29) & 0.36(0.23) & 1.76(1.44) & 1.72(0.89) \\
& \ding{51} & \ding{51} & 4.80 (0.17) & 4.44 (1.56) & 0.93 (0.07)\ddag & 4.58 (1.01)\dag & 1.71 (0.40) \\
& \ding{55} (w/ GPT-5) & \ding{51} & \textbf{4.87(0.12)} & \textbf{4.51(1.34)} & \textbf{0.98(0.02)} & \textbf{4.67(0.94)} & 1.63(0.29) \\
\hline
\multirow{5}{*}{\makecell[c]{DeepSeek-R1-Distill-Qwen-7B}} & \ding{55} & \ding{55} & 3.42 (2.59) & 2.47 (2.21) & 0.50 (0.25) & 2.06 (2.37) & 2.27 (1.03) \\
& \ding{55} & \ding{51} & \textbf{4.09(0.33)} & \textbf{2.73(2.28)} & \textbf{0.73(0.20)} & \textbf{3.60(2.12)} & 2.11(0.26) \\
& \ding{51} & \ding{55} & 3.34(2.53) & 2.44(2.25) & 0.51(0.25)\ddag & 2.28(2.35) & 2.14(0.89) \\
& \ding{51} & \ding{51} & 4.01 (0.08) & 2.19 (1.34) & 0.46 (0.25) & 3.44 (1.79)\ddag & \textbf{2.63 (0.42)} \\
& \ding{55} (w/ GPT-5) & \ding{51} & 4.15(0.27)  & 2.68(2.11) & 0.71(0.18)\dag & 3.54(1.97)\dag & 1.98(0.22) \\
\hline
\multirow{5}{*}{\makecell[c]{LLaMA-3-8B-Instruct}} & \ding{55} & \ding{55} & 3.50 (0.81) & 1.61 (0.53) & 0.38 (0.24) & 1.49 (0.82)\ddag & 2.22 (0.78) \\
& \ding{55} & \ding{51} & 3.35(0.69) & 1.43(0.53) & 0.26(0.19) & 1.42(0.71) & 1.84(0.60) \\
& \ding{51} & \ding{55} & 3.66(0.85) & 1.90(1.20) & 0.47(0.25)\ddag & 1.44(0.81) & \textbf{2.30(0.62)} \\
& \ding{51} & \ding{51} & 3.95 (0.17) & 2.21 (1.24) & 0.80 (0.16)\dag & 2.38 (1.85)\dag & 2.00 (0.18) \\
& \ding{55} (w/ GPT-5) & \ding{51} & \textbf{4.52(0.31)} & \textbf{4.28(1.41)} & \textbf{0.90(0.08)} & \textbf{4.31(1.72)} & 1.82(0.11) \\
\hline
% \midrule
\hline
\multicolumn{8}{|c|}{The models listed below are not compatible with the RLVR training paradigm and are provided for reference only.}\\
\hline
InternLM2.5-7B-Chat     & \ding{55} & \ding{55} & 3.82 (0.97) & 2.20 (1.52) & 0.56 (0.25) & 2.03 (1.71) & 2.35 (0.63) \\
GLM-4-9B-Chat          & \ding{55} & \ding{55} & 3.95 (0.24) & 1.96 (1.25) & 0.64 (0.23) & 2.33 (1.47) & 2.41 (0.38) \\
GLM-4.5 (Closed-source) & \ding{55} & \ding{55} & 4.36 (0.29) & 4.43 (0.93) & 0.94 (--)   & 4.68 (0.67) & 2.78 (0.34) \\
DeepSeek-R1 (Closed-source) & \ding{55} & \ding{55} & 4.60 (0.37)  & 4.66 (0.80) & 0.98 (--) & 4.79 (0.71) & 2.68 (0.39) \\
GPT-4o (Closed-source) & \ding{55} & \ding{55} & 4.04 (0.18) & 2.49 (1.61) & 0.65 (0.23) & 3.09 (1.47) & 2.58 (0.40) \\
GPT-5 (Closed-source) & \ding{55} & \ding{55} & 4.52 (0.25) & 4.92 (--)   & 1.00 (--)   & 4.99 (--)   & 2.88 (0.42) \\
\hline
\end{tabular}
}
% \vspace{-3ex}
\end{table*}

\subsection{Datasets}

To conduct the experiments, as described in Section 3, we construct two datasets: SolverQA and GeneratorQA. Each dataset contains 1,000 samples. For training the ProSolver and ProGenerator models, SolverQA is divided into training, validation, and testing sets with a ratio of 8:1:1. GeneratorQA is split into training and testing sets at a ratio of 9:1.
To further assess the problem-solving capability of the ProSolver model in terms of generalization and robustness, in addition to the SolverQA test set, we incorporate two public benchmark datasets: CMM-Math\footnote{A K–12 mathematics dataset containing over 28k high-quality samples. We randomly extract 266 multiple-choice questions (with complete solutions and options) from its test set. https://github.com/ECNU-ICALK/EduChat-Math.}~\cite{liu2024cmm} and Gaokao-MathQA\footnote{A dataset of mathematics problems from the Chinese National College Entrance Examination (Gaokao). We select 344 multiple-choice questions from its test set for evaluation. https://github.com/ruixiangcui/AGIEval.}~\cite{zhong-etal-2024-agieval}.
All datasets are processed using a unified pipeline. Specifically, multiple-choice questions are converted into a standardized QA format, and all math expressions are normalized into \LaTeX\ format.

\subsection{Backbone Models and Metrics}

We adopt several representative open-source models as backbones to evaluate the generalization capability of our proposed approach, including Qwen2.5-7B-Instruct, Qwen3-8B, DeepSeek-Math-7B-RL, DeepSeek-R1-Distill-Qwen-7B, and LLaMA-3-8B-Instruct.
In addition, we select two comparably sized open-source models—InternLM2.5-7B-Chat and GLM-4-9B-Chat—which do not support the RLVR training paradigm, as supplementary baselines. Furthermore, several closed-source models (e.g., GLM-4.5, DeepSeek-R1, GPT-4o, and GPT-5) are included as reference baselines for comparison with the trained models.

% as the base policy network $\pi_\theta$, where $\theta$ denotes all trainable parameters. 
% Two task-specific training datasets are prepared: $\mathcal{V}_1$ for problem-solving and $\mathcal{V}_2$ for problem-generation. Each data instance $v$ is organized to align with the model’s reasoning workflow, comprising a structured solution or generation template, a template identifier indicating the problem type, the original problem text, and, in the case of $\mathcal{V}_1$, a reference answer used for supervised learning and reward computation.

% The model is trained to produce responses in a standardized, XML-like format containing distinct segments for internal reasoning, final answer, and detailed reasoning process. This design ensures a clear separation between intermediate thought processes and the final output, facilitates accurate reward calculation, and enforces strict adherence to template-driven reasoning. Under the RLVR framework, $\pi_\theta$ is optimized to achieve accuracy, formatting compliance, template conformity, and transparent reasoning.

% We evaluate TVRPO against a broad set of representative models. Strict baselines include: DeepSeek-R1-Distill-Qwen-7B, DeepSeek-Math-7B-RL, Qwen3-8B, Qwen2.5-7B-Instruct, InternLM2.5-7B-Chat, Qwen2.5-14B-Instruct, GLM-4-9B-Chat, Qwen3-14B, DeepSeek-R1, and LLaMA-3-8B-Instruct.
% For upper-bound reference, we additionally report results of closed-source GPT-4o, GPT-5, and GLM-4.5.
% which are not considered direct baselines but illustrate performance ceilings.
% \subsubsection{Problem-solving metric.} 

The evaluation in our experiments is twofold: problem-solving ability and MWP generation ability. For problem-solving ability, we adopt Solution Accuracy (SA) as the evaluation metric, defined as
$\text{SA}=\frac{1}{N}\sum_{i=1}^{N}\mathbb{I}(A_{\text{model}}^{(i)}\equiv A_{\text{gt}}^{(i)})$
where $N$ denotes the total number of questions, $\mathbb{I}(\cdot)$ is the indicator function, and $\equiv$ represents mathematical equivalence between the model-generated answer and the ground truth.
To assess MWP generation ability, we conduct manual evaluation. Drawing on the metric framework proposed in~\cite{jiang-etal-2025-towards-generating}, we define three evaluation dimensions: readability, solvability, and diversity, with particular emphasis on solvability in this study. Two human experts independently score each dimension on a scale from 1 to 5 (with 5 being the highest). If the absolute difference between their scores exceeds 1 point, a third, more experienced expert provides the final adjudication.
The detailed evaluation criteria are as follows:
(1) Readability: language fluency (LF) and logical consistency (LC) in both linguistic expression and mathematical notation;
(2) Solvability: whether the problem admits a valid basic solution (BS), and whether the generated reasoning process is consistent with the final answer (i.e., consistent solvability, CS);
(3) Diversity: the degree of variation (DV) among problems generated under the same template.
Notably, BS is evaluated as a binary metric, whereas the other criteria are scored on a five-point scale.

% [noitemsep, topsep=0pt, left=0pt]
% \begin{itemize}
%     \item Readability: Language fluency (LF) and logical consistency (LC) of language and notation.
%     \item Solvability: Whether problems admit a valid basic solution (BS) and whether the generated reasoning aligns with the answer (consistent solvability, CS).
    % \item \textbf{Controllability}:  difficulty appropriateness, and diversity within the same template.
%     \item Diversity: The diversity (DV) degree of problems within the same template.
% \end{itemize}

\subsection{Experiment Settings}
In our experiments, ProSolver and ProGenerator share identical parameter configurations and training infrastructure, differing only in their respective training datasets and optimization objectives.
Both the maximum prompt length and maximum response length are set to 2,048 tokens. We adopt the GRPO advantage estimator and enable KL-divergence regularization with a coefficient of $1.0 \times 10^{-2}$, combined with a low-variance KL penalty mechanism. During training, the global batch size is set to 128, with a micro-batch size of 4 for parameter updates and 16 for experience sampling. The optimizer follows the AdamW-BF16 configuration, using a fixed learning rate of $1.0 \times 10^{-6}$ and a weight decay of $1.0 \times 10^{-2}$. To improve GPU memory efficiency, we employ Fully Sharded Data Parallel (FSDP) along with CPU parameter offloading.
For each batch, 5 rollouts are generated with a temperature of 1.0 and a Top-p value of 0.99. Chunked prefill technology is applied with a tensor parallelism degree of 4 to enhance generation efficiency. During testing, the temperature is reduced to 0.5, and only a single output is generated per query.
All experiments are conducted on a computing cluster equipped with $8 \times$ A800 80G GPUs.

\begin{table}[t]
\centering
\caption{Study on ablating reward component for MWP generation performance with Qwen2.5-7B-Instruct.}
% \vspace{-2ex}
\label{tab:gen-ablation-results}
\small
% \resizebox{\linewidth}{!}{
\begin{tabular}{|l|c|c|c|}
\hline
Model & \textit{SolverQA} & \textit{CMM-Math} & \textit{Gaokao-MathQA} \\
\hline
ProSolver & \textbf{83.00} & \textbf{70.68} & \textbf{62.50} \\
w/o template reward & 76.00 & 67.67 & 60.17 \\
w/o accuracy reward & 48.00 & 56.02 & 38.95 \\
w/o format reward & 74.00 & 62.78 & 58.14 \\
\hline
\end{tabular}
% }
% \vspace{-2ex}
\caption{Study on ablating reward component for problem-solving (SA, \%) with Qwen2.5-7B-Instruct.}
% \vspace{-1ex}
\label{tab:ablation-results}
\end{table}
\begin{table}[t]
\centering
\small
% \resizebox{\linewidth}{!}{
\begin{tabular}{|l|c|c|c|c|c|c|}
\hline
\multirow{2}{*}{\makecell[c]{Model}} & \multicolumn{2}{c|}{Readability} & \multicolumn{2}{c|}{Solvability} & \multicolumn{1}{c|}{Diversity} \\
\cline{2-6}
 & LF(1-5) & LC(1-5) & BS(0-1) & CS(1-5) & DV(1-5) \\
\hline
ProGenerator & \textbf{3.93} & \textbf{2.30} & \textbf{0.66} & \textbf{2.96} & \textbf{2.35} \\
w/o solvability reward & 3.92 & 2.22 & 0.61 & 2.68 & 2.22 \\
w/o accuracy reward & 3.88 & 2.48 & 0.61 & 2.82 & 2.30 \\
w/o format reward & 3.22 & 1.75 & 0.29 & 2.02 & 1.80 \\
% ProGenerator\_7B & 4.33 & 3.94 & 0.88 & 3.86 & 1.42 \\
\hline
\end{tabular}
% }
% \vspace{-2ex}
\end{table}

\begin{figure}
    \centering
    \includegraphics[width=0.85\linewidth]{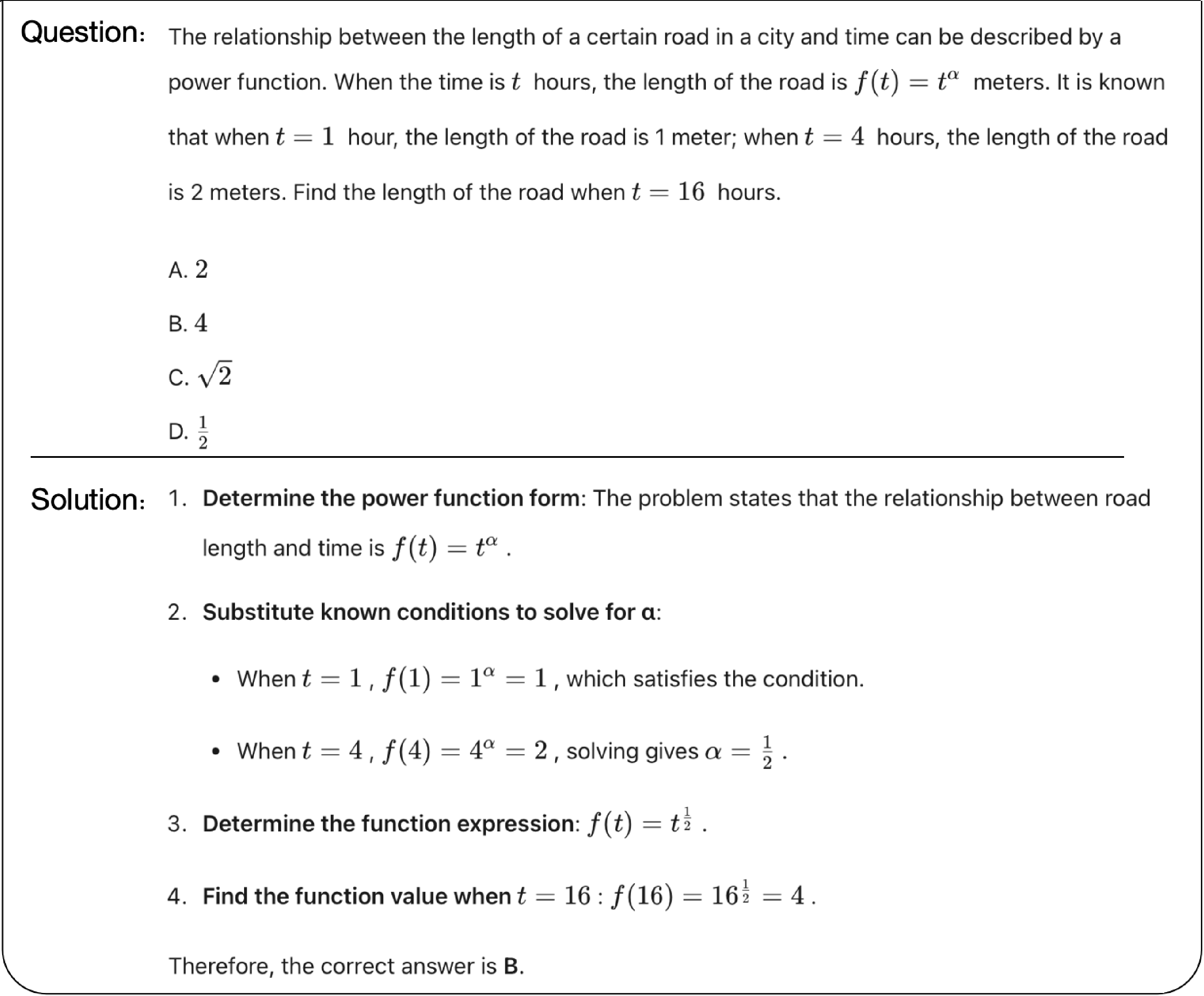}
    \caption{A math word problem generated by TVRPO based on DeepSeek-R1-Distill-Qwen-7B.}
    \label{fig:case3}
\end{figure}
\subsection{Results and Analysis}\label{sec:analysis}
The evaluation results for problem-solving ability are presented in Table~\ref{problem-solving-results}. We compare the performance of the ProSolver models built on various open-source backbones. The results consistently demonstrate that the proposed SEPO method significantly enhances problem-solving performance, particularly for relatively small-scale models. In most cases, the ProSolver models outperform their open-source counterparts. Although a performance gap remains compared with the latest closed-source models, the consistent improvements achieved on open-source backbones highlight the practical value of our method and its potential to further benefit other larger models.

Table~\ref{tab:read_solve} reports the evaluation results for MWP generation ability of the ProGenerator models. After training with TVRPO, all backbone models exhibit substantial and consistent improvements across all evaluation metrics, with especially notable gains in solvability. These improvements are observed when applying SEPO, GCPO, or both. For example, using GPT-5 as the ProSolver, which provides much stronger problem-solving ability, mostly yields the best solvability performance. However, the ProGenerator trained with the full SEPO and GCPO pipeline achieves either the second- or third-best results. In particular, DeepSeek-Math-7B-RL obtains a BS score of 0.93 and a CS score of 4.58, closely approaching the performance of leading closed-source models despite having only 7B parameters.

% For example, although with GPT-5 as the ProSolver, which means much strong problem-solving ability, can achieve the best solvability performance, the ProGenerator with complete SEPO and GCPO can achieve either the second or the third best values, especially DeepSeek-Math-7B-RL achieves a BS score of 0.93 and a CS score of 4.58, closely approaching the performance of leading closed-source models despite having only 7B parameters.

The results in Table~\ref{problem-solving-results} and~\ref{tab:read_solve} underscore the effectiveness of the RLVR training paradigm, together with small-scale but carefully curated training datasets and the proposed reward design, in significantly improving MWP generation capability. Moreover, the relatively small variance observed in BS scores indicates stable problem-solving performance, whereas the comparatively larger variance in CS scores suggests fluctuations in reasoning consistency. 
Overall, the observed improvements align closely with the training objectives, further validating the effectiveness of the proposed approach—particularly for real-world applications that place strong emphasis on low resource consumption and high efficiency, (i.e., return on investment, ROI).

\begin{figure}
    \centering
    \includegraphics[width=0.85\linewidth]{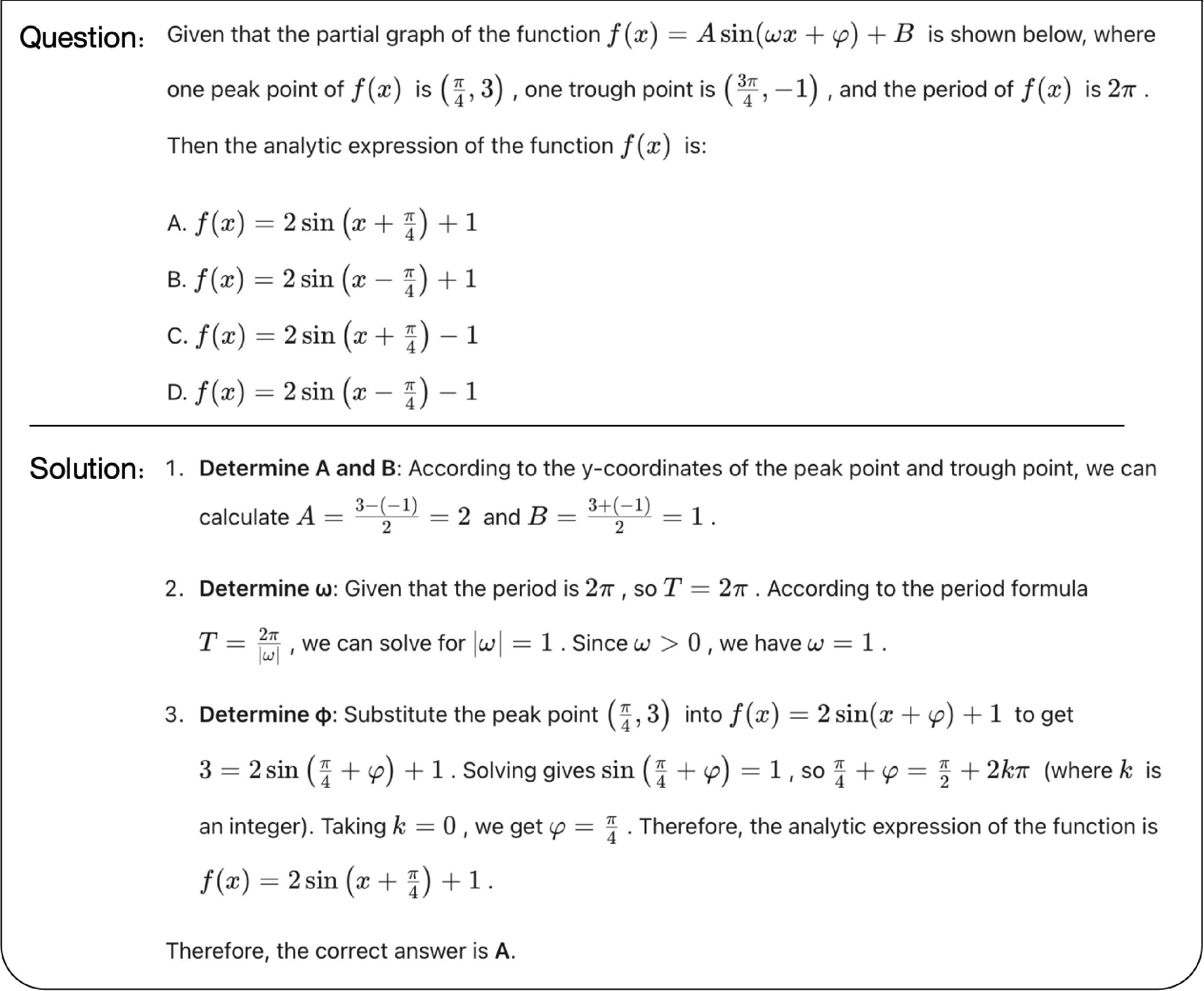}
    \caption{A math word problem generated by TVRPO based on Qwen3-8B.}
    \label{fig:case2}
\end{figure}

\subsection{Ablation Study}
We conduct ablation studies to analyze the training effectiveness of both the ProSolver and ProGenerator models.
For ProSolver, we remove each reward component individually to construct three variant models: without the template reward (w/o template reward), without the accuracy reward (w/o accuracy reward), and without the format reward (w/o format reward). The results in Table~\ref{tab:ablation-results} indicate that all reward components positively contribute to improving problem-solving performance, with the accuracy reward exerting the most significant impact. Specifically, removing the format reward leads to an increase in invalid or missing answers, while excluding the template reward reduces compliance with multi-step reasoning structures. %\verb|\boxed{}|

Table~\ref{tab:gen-ablation-results} presents the ablation results for ProGenerator. Similarly, we construct variant models by removing the solvability reward, the accuracy reward, and the format reward, respectively. The findings show that eliminating the accuracy reward increases mismatches between solver and generator answers. Removing the format reward substantially decreases consistent solvability (CS) and results in more malformed outputs. Excluding the solvability reward preserves readability to some extent but produces a higher proportion of unsolvable problems. Furthermore, without the solvability reward, the model tends to generate easier and less diverse problems, indicating a bias toward lower-complexity outputs.
% \begin{figure*}[htbp]
% 	\centering
% 	\subfloat[An MWP generated by TVRPO based on DeepSeek-R1-Distill-Qwen-7B.]{\includegraphics[width=1\columnwidth]{图片3.png}}\hspace{5pt}
% 	\subfloat[An MWP generated by TVRPO based on Qwen3-8B.]{\includegraphics[width=1\columnwidth]{图片2.png}}\\
% 	\caption{Two examples generated by TVRPO trained LLMs, whose problems are solvable and the generated answers are correct.}
% \end{figure*}

\subsection{Case Study}
We provide some cases to show the performance of the TVRPO approach with different backbone LLMs, as an example in Figure~\ref{fig:case1}. We verify them and all the solutions are correct, thereby indicating that these problems are solvable. More examples can be referred in the section of Appendix.

% (w/o solvability reward)
% (w/o accuracy reward)
% (w/o format reward)

\section{Conclusion}

In this paper, we investigate whether enhanced problem-solving ability contributes to MWP generation and propose TVRPO, a two-stage reinforcement learning framework that explicitly connects problem-solving verification with MWP generation. To realize this framework, we introduce Solver-Enhanced Policy Optimization (SEPO) in Stage 1 to train the ProSolver model, and Generation-Calibrated Policy Optimization (GCPO) in Stage 2 to train the ProGenerator model. Both stages are supported by carefully constructed small-scale training datasets and newly designed reward functions, including template, accuracy, solvability, and format rewards. By explicitly strengthening the solver model and employing it as one of the reward models to guide the generation process, our approach substantially improves the solvability of generated MWPs. Experiments demonstrate that stronger problem-solving abilities in LLMs, even in relatively small models, can translate into superior MWP generation performance.

In future work, we will explore the performance of the proposed TVRPO method on larger models, such as 14B and 72B models. We will also prepare larger-scale datasets to further investigate the upper bound of leveraging problem-solving ability to improve the solvability of MWP generation. The weights assigned to different reward components may affect the training process and should therefore be tuned to identify the optimal combination. Additionally, interactive or adversarial training methods between the solver model and the generator model may be promising for mutually enhancing their capabilities.

% \section*{Acknowledgement}
\begin{credits}
\ackname 
This work is supported by Shanghai Science International Cooperation Project, China (Grant No. 24170790602), Program of Shanghai Committee of Science and Technology, China (Grant No. 24511103204 and 25511107403), and Natural Science Foundation of Shanghai (Grant No. 25ZR1401273). Zhuoxuan Jiang is the corresponding author.
% We thank all the anonymous reviewers for their insightful and constructive comments. 

\discintname 
The authors declare that they have no known competing financial interests or personal relationships that could have appeared to influence the work reported in this paper.
\end{credits}
% In future work, we plan to explore more advanced modeling methods to further connect problem-solving ability with mathematical content generation, and to expand evaluation from additional perspectives within math education.
% \clearpage
% \bibliographystyle{acl_natbib}
\bibliographystyle{splncs04}
\bibliography{ijcai26}

% \clearpage
\appendix

\section{More Cases}
% We provide some cases to show the performance of the TVRPO approach with different backbone LLMs. All the solutions are correct, thereby indicating that these problems are solvable.
\begin{figure}[htbp]
    \centering
    \includegraphics[width=0.85\linewidth]{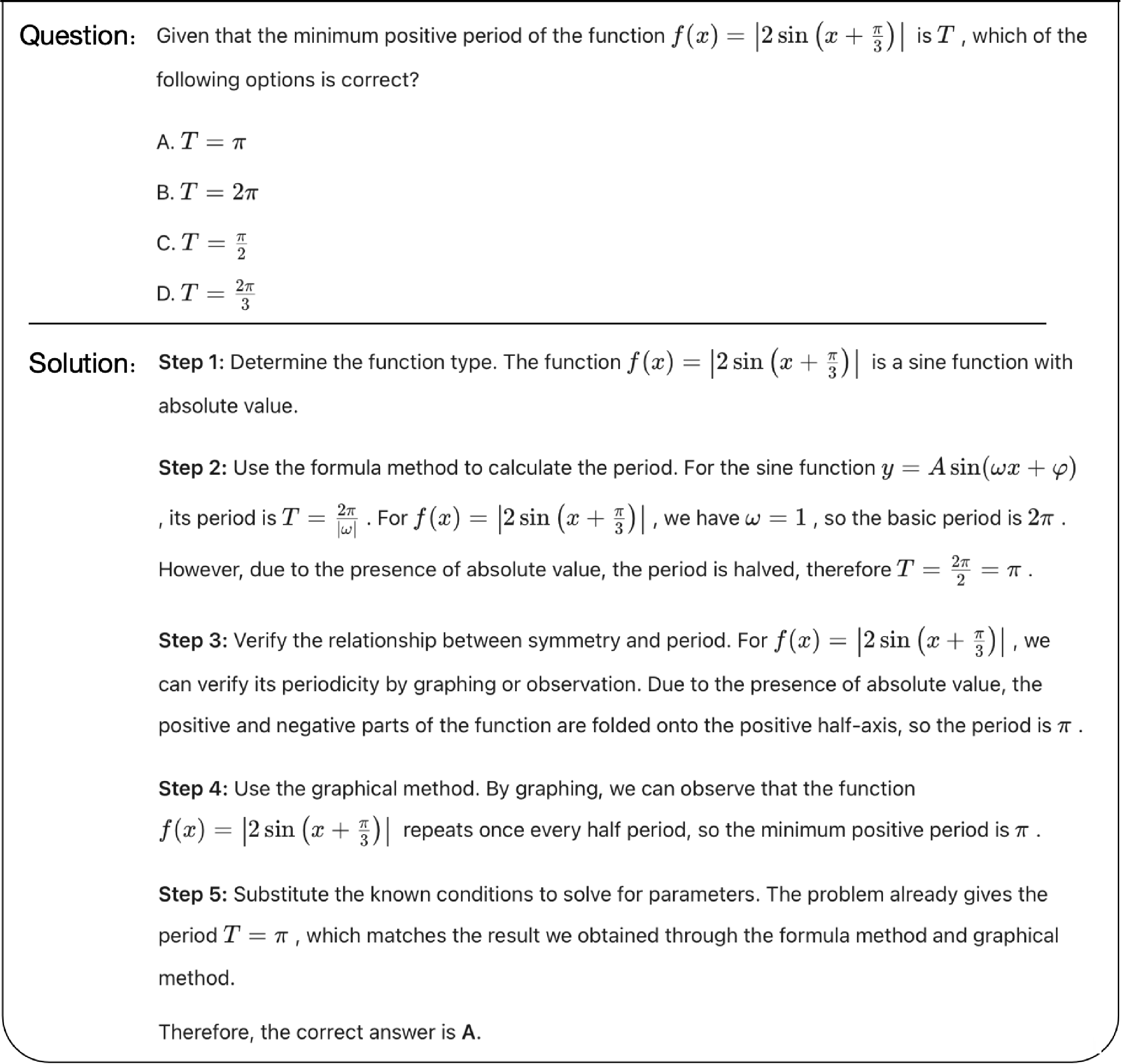}
    \caption{A math word problem generated by TVRPO based on Qwen2.5-7B-Instruct.}
    \label{fig:case1}
\end{figure}
% \begin{figure*}
%     \centering
%     \includegraphics[width=1\linewidth]{图片2.png}
%     \caption{A math word problem generated by TVRPO based on Qwen3-8B.}
%     \label{fig:case2}
% \end{figure*}
% \begin{figure*}
%     \centering
%     \includegraphics[width=1\linewidth]{图片3.png}
%     \caption{A math word problem generated by TVRPO based on DeepSeek-R1-Distill-Qwen-7B.}
%     \label{fig:case3}
% \end{figure*}
\begin{figure*}
    \centering
    \includegraphics[width=0.85\linewidth]{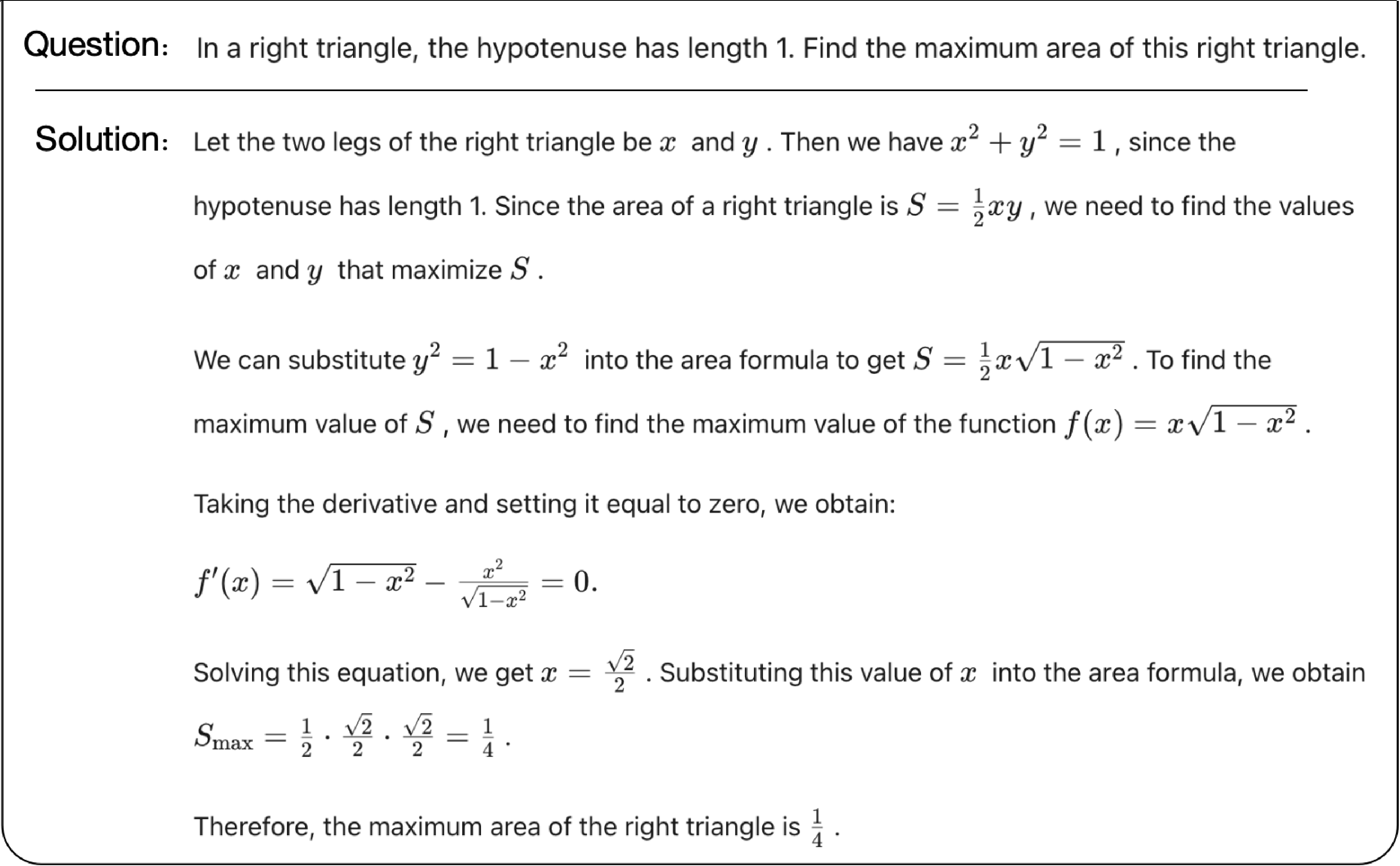}
    \caption{A math word problem generated by TVRPO based on DeepSeek-Math-7B-RL.}
    \label{fig:case4}
\end{figure*}
\begin{figure*}
    \centering
    \includegraphics[width=0.85\linewidth]{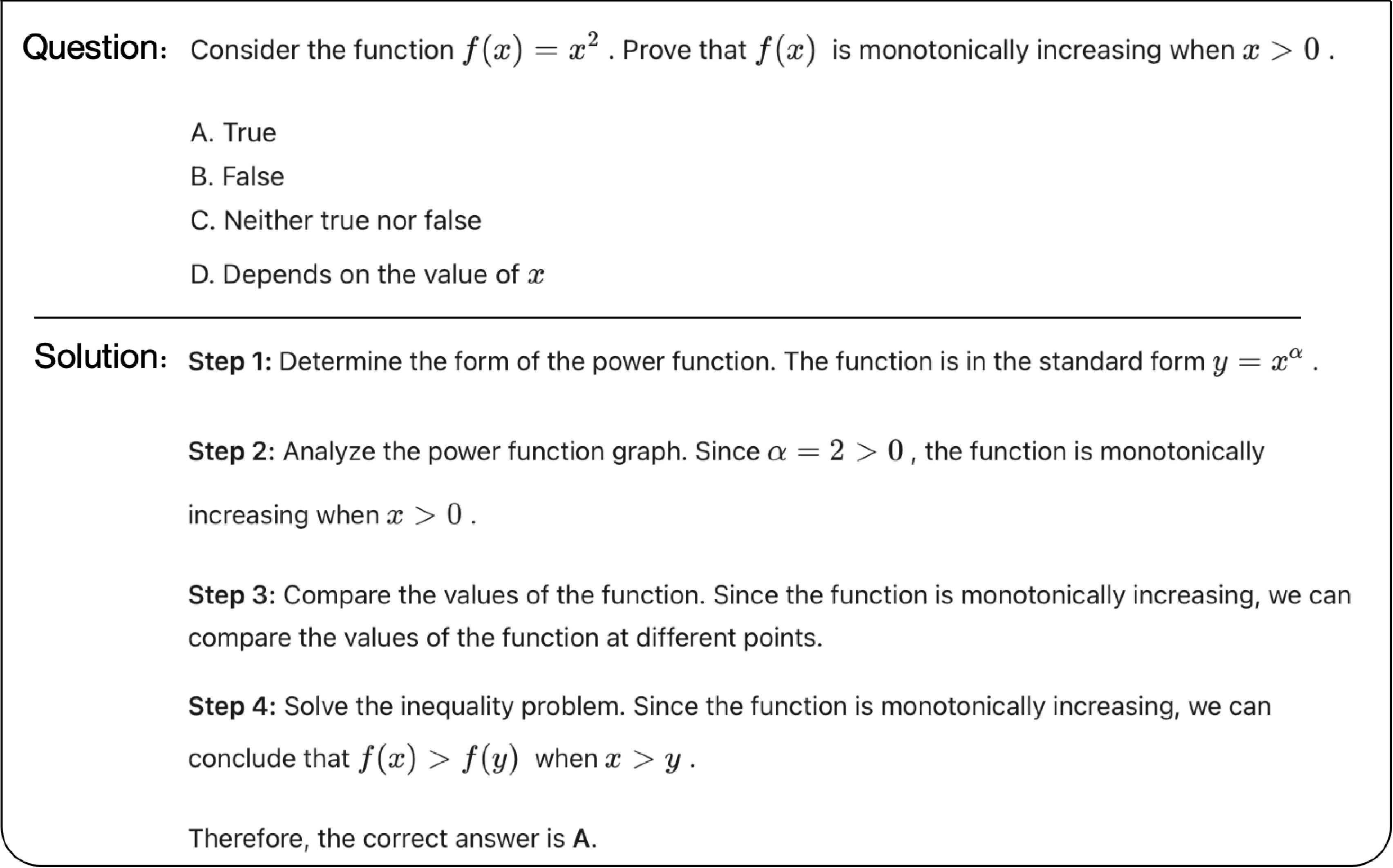}
    \caption{A math word problem generated by TVRPO based on LLaMA-3-8B-Instruct.}
    \label{fig:case5}
\end{figure*}


%
% the environments 'definition', 'lemma', 'proposition', 'corollary',
% 'remark', and 'example' are defined in the LLNCS documentclass as well.
%

\end{document}